\documentclass[letterpaper]{article} 
\usepackage{aaai2027}  
\usepackage[hyphens]{url}  
\usepackage{graphicx} 
\usepackage{natbib}  
\usepackage{caption} 
\usepackage{algorithm}
\usepackage{algorithmic}

\usepackage[table,xcdraw]{xcolor}
\usepackage{enumitem}
\usepackage{multirow}
\usepackage{amsthm,amsmath,amssymb}
\usepackage{mathrsfs}
\usepackage{pifont}

\usepackage{newfloat}
\usepackage{listings}
\DeclareCaptionStyle{ruled}{labelfont=normalfont,labelsep=colon,strut=off} 
\floatstyle{ruled}
\newfloat{listing}{tb}{lst}{}
\floatname{listing}{Listing}

\usepackage{booktabs}

\title{HERA: High Effective Rank Adaptation via Kronecker-Structured Bases for Parameter-Efficient Fine-Tuning}
\author{
    Changya Li\textsuperscript{\rm 1},
    Xiaotong Zhang\textsuperscript{\rm 1},
    Haotian Gao\textsuperscript{\rm 1},
    Feng Zhang\textsuperscript{\rm 1},
    Hongjian Gan\textsuperscript{\rm 2}, 
    Han Liu\textsuperscript{\rm 1}\thanks{Corresponding author.}
}
\affiliations{
    \textsuperscript{\rm 1} Dalian University of Technology, Dalian, China\\
    \textsuperscript{\rm 2} Shanghai ModAgent Homing Technology Co., Ltd., Shanghai, China\\
    lichangya.dut@gmail.com, zxt.dut@hotmail.com, haotian.dlut@gmail.com, \\fengzhang@dlut.edu.cn, ganhj@modagent-homing.com,  liu.han.dut@gmail.com

}

\begin{document}

\maketitle

\begin{abstract}
Parameter-Efficient Fine-Tuning (PEFT) methods adapt large language models to downstream tasks by updating only a small number of parameters. Although LoRA is widely adopted for its simplicity and efficiency, its low-rank constraint may limit the expressive capacity of updates, particularly for complex reasoning tasks. Existing high-rank variants alleviate this bottleneck, but often rely on restricted update structures, offer limited adaptability of update directions, or incur increased memory overhead. In this paper, we propose HERA, a novel adaptation method that enables high effective rank updates while maintaining a low parameter count. Viewing the update weight through the lens of Singular Value Decomposition (SVD), we decouple the delta weight into an input basis, spectral scaling, and an output basis. To reduce parameter counts and keep the computational overhead moderate, we parameterize the input and output basis with Kronecker products of smaller matrices, while freezing the input module during training. Furthermore, to avoid concentration on only a few dominant directions, we introduce a regularization constraint on the spectral coefficients to explicitly enhance the effective rank. Experiments on mathematical and commonsense reasoning tasks across Gemma-7B, LLaMA-3-8B, and Qwen2.5-14B demonstrate the effectiveness of HERA.
\end{abstract}


\section{Introduction}
With the continuous advancement of large language models (LLMs) \cite{DBLP:journals/corr/abs-2601-03267, DBLP:journals/corr/abs-2505-09388}, natural language processing tasks shift toward the pre-training and fine-tuning paradigm. However, as model sizes continue to grow, updating and storing a complete model for each downstream task becomes increasingly impractical, leading to substantial storage overhead and higher training costs. To address this issue, PEFT methods \cite{DBLP:journals/natmi/DingQYWYSHCCCYZWLZCLTLS23,DBLP:journals/tmlr/HanGL0Z24} emerge, aiming to adapt pre-trained models to downstream tasks by updating only a small number of trainable parameters while keeping most pre-trained parameters frozen to achieve a better trade-off among parameter efficiency, expressive capacity, and training stability.

Among these methods, Low-Rank Adaptation (LoRA) \cite{lora} attracts attention due to its simplicity and efficiency. The core idea is to freeze the pre-trained model and constrain the weight updates to a low-rank subspace. In this way, LoRA substantially reduces the number of trainable parameters and the computational cost. However, recent studies \cite{hira,randlora} point out that the low-rank constraint limits the expressive capacity. This issue is especially critical in complex reasoning tasks, such as commonsense and mathematical reasoning, where low-rank updates may fail to capture the high-dimensional semantic and reasoning patterns. Motivated by this observation, we propose a more efficient parameter update mechanism to alleviate the low-rank bottleneck and achieve a better trade-off between performance and parameter efficiency on challenging downstream tasks.

Recent studies explore high-rank adaptation from different perspectives. MELoRA \cite{melora} trains multiple mini-LoRA modules in parallel and organizes their updates into a block-diagonal structure, thereby increasing the update rank with relatively few trainable parameters. However, this block-diagonal structure may restrict interactions across different feature partitions. HiRA \cite{hira} applies an element-wise Hadamard interaction between the frozen pre-trained weight and a learnable low-rank matrix, enabling higher-rank updates without increasing the standard LoRA parameter budget, but does not explicitly disentangle update directions from their scaling strengths. RandLoRA \cite{randlora} constructs high-rank updates by combining multiple predefined random bases with learnable diagonal scaling coefficients. Although parameter-efficient, its update directions are largely determined by fixed random bases, limiting their adaptability during fine-tuning, while combining multiple bases introduces additional training overhead. Overall, these methods achieve high-rank adaptation, but may suffer from restricted update structures, limited adaptability of update directions, or additional computational overhead.

To minimize both parameter count and computational cost, we parameterize the input and output basis matrices as Kronecker products of smaller matrices. Drawing on prior studies \cite{lorafa,asymmetryloRA} that show the input subspace has limited impact on adaptation performance, we freeze the randomly initialized input module and only train the singular value scaling matrix along with the output basis, employing Cayley parameterization to stably preserve its orthogonality during training. This Kronecker structure circumvents the need to directly store and compute large-scale high-rank matrices, reducing overhead during both training and inference. Furthermore, to maximize the expressive capacity, we introduce a regularization constraint on the singular value vector. This prevents the common degradation where a few singular values become disproportionately large while others vanish. By explicitly promoting a more balanced singular value distribution to boost the effective rank, this regularization encourages broader utilization of its expanded representation space to capture the complex features required for reasoning tasks. Finally, we conduct experiments on mathematical reasoning and commonsense reasoning benchmarks, and evaluate on three models Gemma-7B, LLaMA-3-8B, and Qwen2.5-14B, demonstrating the effectiveness of our method. 


\section{Related Work}
\subsection{Parameter-Efficient Fine-Tuning}
As the scale of LLMs continues to grow, full fine-tuning for each downstream task becomes increasingly expensive in terms of computation and storage. PEFT methods address this issue by adapting pre-trained models with only a small number of trainable parameters. Existing PEFT approaches can be broadly categorized into three groups. Partial fine-tuning methods \cite{fishermask,bitfit} selectively update a small subset of pre-trained parameters. Additive methods, including adapters \cite{sadapter,adapterdrop,padapter} and prompt-based tuning \cite{prompt/tuning,p-tuning,prefix/tuning}, introduce lightweight trainable modules or continuous prompts while keeping most model parameters frozen. Reparameterization-based methods instead represent weight updates using compact parameterizations. LoRA and its variants \cite{lora,dora,lora-pro,dude} employs low-rank factorization to reduce adaptation costs, while KronA \cite{krona} leverages Kronecker-structured parameterization for parameter-efficient weight updates. Overall, PEFT methods reduce adaptation overhead by restricting optimization to compact sets of trainable parameters.

\subsection{LoRA-Based Methods}
Despite its efficiency, the low-rank parameterization of LoRA restricts the rank and may limit the expressiveness of weight updates. Recent studies have explored more expressive LoRA-based parameterizations. MoRA \cite{mora} replaces the conventional low-rank factors with a square trainable matrix and uses parameter-free operators for input compression and output expansion. MELoRA \cite{melora} combines multiple mini-LoRA modules in a block-diagonal structure to increase the update rank with relatively few parameters. HiRA \cite{hira} generates high-rank updates through an element-wise Hadamard interaction between the frozen pre-trained weight and a learnable low-rank matrix. RandLoRA \cite{randlora} constructs high-rank updates using multiple fixed random bases with learnable diagonal scaling coefficients. Beyond directly increasing the update rank, TopLoRA \cite{toplora} dynamically modulates LoRA weights through token-dependent projections, enabling fine-grained token-wise adaptation without increasing the rank of the underlying LoRA update. These approaches enhance the expressiveness of LoRA through different parameterization strategies while retaining parameter efficiency.

\section{Preliminaries}

\subsection{Problem Definition}

For a pre-trained weight matrix $\mathbf{W}_0 \in \mathbb{R}^{d_o \times d_i}$, we denote its task-specific update by $\Delta\mathbf{W}$, yielding the adapted weight:
\begin{equation}
\mathbf{W}' = \mathbf{W}_0 + \Delta\mathbf{W}.
\end{equation}
Full fine-tuning directly optimizes $\Delta\mathbf{W}$ without explicit structural constraints, offering high adaptation flexibility but requiring updates to the full model. In contrast, parameter-efficient fine-tuning represents $\Delta\mathbf{W}$ with a compact set of trainable parameters. LoRA parameterizes the update as:
\begin{equation}
\Delta\mathbf{W} = \mathbf{B}\mathbf{A},
\end{equation}
where $\mathbf{A} \in \mathbb{R}^{r \times d_i}$ and $\mathbf{B} \in \mathbb{R}^{d_o \times r}$, with $r \ll \min(d_o,d_i)$. This reduces the trainable parameters from $d_od_i$ to $r(d_o+d_i)$, while constraining $\operatorname{rank}(\Delta\mathbf{W}) \le r$. Increasing $r$ expands the available update directions but also increases parameter and computational costs. Our goal is therefore to obtain expressive high-dimensional updates without sacrificing parameter efficiency.

\subsection{Effective Rank}

For an update matrix $\Delta\mathbf{W}$ with singular value decomposition:
\begin{equation}
\Delta\mathbf{W}
=
\mathbf{U}\boldsymbol{\Sigma}\mathbf{V}^{\top},
\end{equation}
where $\boldsymbol{\Sigma}=\operatorname{diag}(\sigma_1,\ldots,\sigma_R)$ and $R=\operatorname{rank}(\Delta\mathbf{W})$, the algebraic rank is determined by the number of nonzero singular values and therefore reflects the number of independent directions contained in the update. However, these directions may contribute very differently. When only a few singular values are large while most others are close to zero, the update is effectively dominated by a small subset of directions despite having a high algebraic rank. To account for both the number of available directions and the distribution of their contributions, we consider the effective rank. Let $p_i=\sigma_i/\sum_{j=1}^{R}\sigma_j$, the effective rank is defined as
\begin{equation}
\operatorname{erank}(\Delta\mathbf{W})
=
\exp\left(
-\sum_{i=1}^{R} p_i\log p_i
\right).
\end{equation}
A larger effective rank indicates that the update is more evenly distributed across multiple singular directions, whereas a smaller effective rank indicates that its contribution is concentrated in only a few dominant directions.

\begin{figure*}[t]
    \centering
    \includegraphics[width=\linewidth]{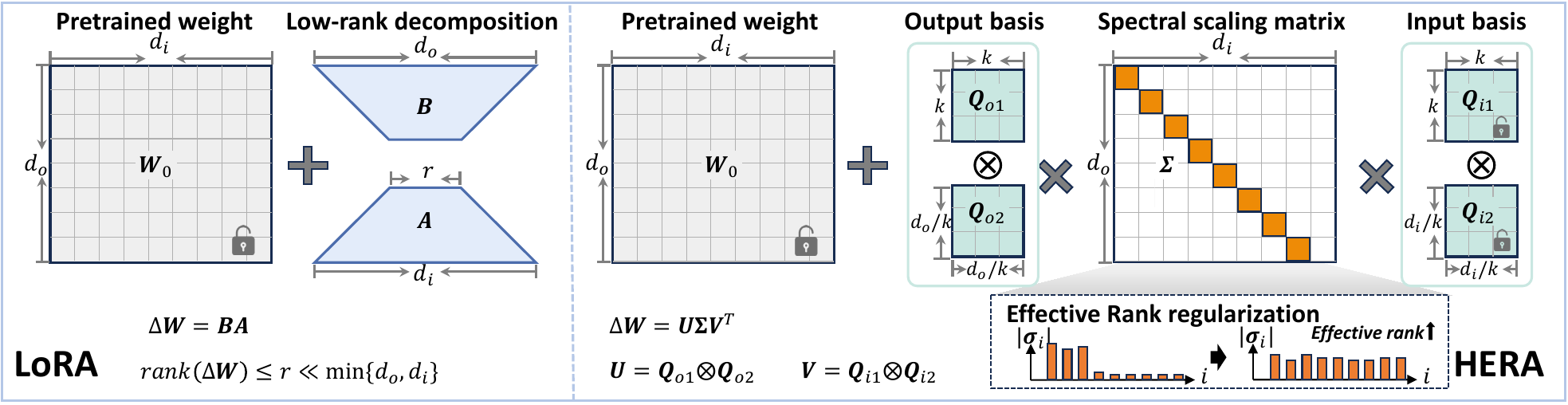}
    \caption{
    LoRA parameterizes the update as $\Delta \mathbf{W}=\mathbf{B}\mathbf{A}$, which restricts the update matrix to a low-rank space with $\mathrm{rank}(\Delta \mathbf{W})\le r$. In contrast, our method decomposes the update as $\Delta \mathbf{W}=\mathbf{U}\mathbf{\Sigma} \mathbf{V}^{\top}$, where the input and output subspaces are parameterized by Kronecker-structured matrices. The rank regularization encourages a more uniform singular-value distribution, leading to a higher effective rank and stronger update expressiveness while maintaining parameter efficiency.
    }
    \label{fig:framework}
\end{figure*}

\subsection{Kronecker Product}

Given $\mathbf{R}_1\in\mathbb{R}^{d_1\times d_1}$ and $\mathbf{R}_2\in\mathbb{R}^{d_2\times d_2}$, their Kronecker product constructs a larger matrix:
\begin{equation}
    \mathbf{R}=\mathbf{R}_1\otimes\mathbf{R}_2\in\mathbb{R}^{d_1d_2\times d_1d_2}.
\end{equation}
Thus, the Kronecker product of two small matrices can construct a much larger matrix. The Kronecker product also preserves orthogonality. If $\mathbf{R}_1$ and $\mathbf{R}_2$ are orthogonal, i.e., $\mathbf{R}_1^\top\mathbf{R}_1=\mathbf{I}$ and $\mathbf{R}_2^\top\mathbf{R}_2=\mathbf{I}$, then using 
$(\mathbf{E}\otimes\mathbf{F})^\top=\mathbf{E}^\top\otimes\mathbf{F}^\top$
and
$(\mathbf{E}\otimes\mathbf{F})(\mathbf{G}\otimes\mathbf{H})=(\mathbf{E}\mathbf{G})\otimes(\mathbf{F}\mathbf{H})$, we have
\begin{equation}
\begin{aligned}
\mathbf{R}^\top\mathbf{R}
=
(\mathbf{R}_1^\top\mathbf{R}_1)
\otimes
(\mathbf{R}_2^\top\mathbf{R}_2) 
=
\mathbf{I}.
\end{aligned}
\end{equation}
Therefore, the Kronecker product of two orthogonal matrices remains orthogonal.

\section{The Proposed Method}

Building on the spectral decomposition introduced in the preliminaries, we parameterize the weight update as:
\begin{equation}
\mathbf{W}'
=
\mathbf{W}_0
+
\mathbf{U}\mathbf{\Sigma}\mathbf{V}^{\top},
\end{equation}
where $\mathbf{U}\in\mathbb{R}^{d_o\times d_o}$ and $\mathbf{V}\in\mathbb{R}^{d_i\times d_i}$ are orthogonal matrices whose columns form the output and input bases, and $\mathbf{\Sigma}\in\mathbb{R}^{d_o\times d_i}$ is a diagonal spectral scaling matrix. Let $m=\min(d_o,d_i)$ and denote its diagonal entries by $\boldsymbol{\sigma}=(\sigma_1,\ldots,\sigma_m)$. Unlike the conventional SVD, we do not constrain $\sigma_i$ to be non-negative during optimization, since $|\sigma_i|$ corresponds to the singular value associated with the $i$-th pair of basis directions. This formulation separates the update into three components: the input and output bases, which determine the available update directions, and the spectral coefficients, which control the contribution of each direction. We introduce a Kronecker-structured basis parameterization for the input and output bases, followed by an effective-rank spectral enhancement strategy to improve the utilization of the available update directions, as illustrated in Figure~\ref{fig:framework}.

\subsection{Kronecker-Structured Basis Parameterization}

Directly parameterizing the full bases $\mathbf{U}$ and $\mathbf{V}$ incurs quadratic parameter costs. To obtain full-dimensional orthogonal bases more efficiently, we parameterize them using Kronecker products:
\begin{equation}
\mathbf{V}
=
\mathbf{Q}_{i1}\otimes\mathbf{Q}_{i2},
\qquad
\mathbf{U}
=
\mathbf{Q}_{o1}\otimes\mathbf{Q}_{o2},
\end{equation}
where
$\mathbf{Q}_{i1}\in\mathbb{R}^{k\times k}$,
$\mathbf{Q}_{i2}\in\mathbb{R}^{\frac{d_i}{k}\times\frac{d_i}{k}}$,
$\mathbf{Q}_{o1}\in\mathbb{R}^{k\times k}$, and
$\mathbf{Q}_{o2}\in\mathbb{R}^{\frac{d_o}{k}\times\frac{d_o}{k}}$
are orthogonal matrices, where both $d_i$ and $d_o$ are divisible by $k$. For simplicity and to avoid introducing additional hyperparameters, we use a single shared $k$ for both the input and output factorizations. Since the Kronecker product preserves orthogonality, both $\mathbf{U}$ and $\mathbf{V}$ remain orthogonal while being represented by substantially smaller factors. In particular, the representation cost is reduced from $d_i^2$ to $k^2+(d_i/k)^2$ for the input basis and from $d_o^2$ to $k^2+(d_o/k)^2$ for the output basis.

For the input basis, following the observation that the input-side projection has a relatively limited impact on adaptation performance \cite{lorafa}, we initialize $\mathbf{Q}_{i1}$ and $\mathbf{Q}_{i2}$ as random orthogonal matrices and keep them fixed throughout training. Consequently, $\mathbf{V}$ provides a complete orthonormal set of input directions without introducing additional trainable parameters on the input side.

In contrast, the output basis $\mathbf{U}$ is optimized to adapt the output directions to the downstream task. To preserve orthogonality throughout training, we parameterize each output factor using the Cayley transform \cite{oft}. Specifically, for an unconstrained trainable matrix $\mathbf{M}$, we first construct the skew-symmetric matrix
$\mathbf{S}=\frac{1}{2}(\mathbf{M}-\mathbf{M}^{\top})$,
and obtain the corresponding orthogonal factor as:
\begin{equation}
\mathbf{Q}
=
(\mathbf{I}-\mathbf{S})
(\mathbf{I}+\mathbf{S})^{-1}.
\end{equation}
Since $\mathbf{S}^{\top}=-\mathbf{S}$, the resulting matrix satisfies $\mathbf{Q}^{\top}\mathbf{Q}=\mathbf{I}$. We therefore optimize only the unconstrained matrices $\mathbf{M}_{o1}$ and $\mathbf{M}_{o2}$, while constructing $\mathbf{Q}_{o1}$ and $\mathbf{Q}_{o2}$ during the forward pass. Overall, the input basis remains fixed, whereas the output basis is adaptively learned through compact Kronecker-structured orthogonal factors.

\subsection{Effective-Rank Spectral Enhancement}

Since $\mathbf{U}$ and $\mathbf{V}$ are orthogonal, the rank of $\Delta\mathbf{W}$ is determined by the nonzero entries of $\boldsymbol{\Sigma}$. However, the update may still be dominated by only a few spectral directions when the magnitudes of $\boldsymbol{\sigma}$ are highly concentrated. To encourage a more balanced spectral distribution and improve the effective rank, we normalize the absolute spectral coefficients as:
\begin{equation}
p_j
=
\frac{|\sigma_j|}
{\sum_{\ell=1}^{m}|\sigma_\ell|},
\qquad
m=\min(d_o,d_i).
\label{eq:p}
\end{equation}
We then introduce the entropy-based regularization term
\begin{equation}
\mathcal{L}_{\mathrm{rank}}
=
\sum_{j=1}^{m} p_j\log p_j,
\end{equation}
whose minimization encourages a more uniform distribution over spectral directions and consequently a higher effective rank. The final training objective is
\begin{equation}
\mathcal{L}
=
\mathcal{L}_{\mathrm{task}}
+
\lambda\mathcal{L}_{\mathrm{rank}},
\end{equation}
where $\lambda$ controls the strength of the spectral regularization.

\begin{algorithm}[t]
\caption{Training Procedure of HERA}
\label{alg:ours}
\begin{algorithmic}[1]
\STATE \textbf{Input:} Frozen weight $\mathbf{W}_0$,  Kronecker size $k$, regularization weight $\lambda$
\STATE \textbf{Output:} Adapted weight $\mathbf{W}'$

\STATE Initialize fixed orthogonal matrices $\mathbf{Q}_{i1},\mathbf{Q}_{i2}$ and trainable parameters $\boldsymbol{\sigma},\mathbf{M}_{o1},\mathbf{M}_{o2}$
\FOR{each training step}
\STATE Sample mini-batch activations $\mathbf{X} \in \mathbb{R}^{d_i \times BL}$ 
\STATE $\mathbf{S}_{o1}\leftarrow\frac{1}{2}(\mathbf{M}_{o1}-\mathbf{M}_{o1}^{\top})$, $\mathbf{Q}_{o1}\leftarrow(\mathbf{I}-\mathbf{S}_{o1})(\mathbf{I}+\mathbf{S}_{o1})^{-1}$
\STATE $\mathbf{S}_{o2}\leftarrow\frac{1}{2}(\mathbf{M}_{o2}-\mathbf{M}_{o2}^{\top})$, $\mathbf{Q}_{o2}\leftarrow(\mathbf{I}-\mathbf{S}_{o2})(\mathbf{I}+\mathbf{S}_{o2})^{-1}$

\STATE Compute $\Delta\mathbf{Y}=(\mathbf{Q}_{o1}\!\otimes\!\mathbf{Q}_{o2})
\mathbf{\Sigma}
(\mathbf{Q}_{i1}\!\otimes\!\mathbf{Q}_{i2})^{\top}\mathbf{X}$ without forming full Kronecker matrices
\STATE $\mathbf{Y}'\leftarrow\mathbf{W}_0\mathbf{X}+\Delta\mathbf{Y}$
\STATE Compute task loss $\mathcal{L}_{\mathrm{task}}$ and effective-rank loss $\mathcal{L}_{\mathrm{rank}}$
\STATE Update $\boldsymbol{\sigma},\mathbf{M}_{o1},\mathbf{M}_{o2}$
\ENDFOR
\STATE $\mathbf{W}'\leftarrow\mathbf{W}_0+(\mathbf{Q}_{o1}\otimes\mathbf{Q}_{o2})\mathbf{\Sigma}(\mathbf{Q}_{i1}\otimes\mathbf{Q}_{i2})^{\top}$

\STATE \textbf{return} $\mathbf{W}'$
\end{algorithmic}
\end{algorithm}

\subsection{Overall Formulation of HERA}

Combining the Kronecker-structured basis parameterization with the spectral enhancement, the adapted weight can be formulated as:
\begin{equation}
\mathbf{W}'
=
\mathbf{W}_0
+
(\mathbf{Q}_{o1} \otimes \mathbf{Q}_{o2})
\mathbf{\Sigma}
(\mathbf{Q}_{i1} \otimes \mathbf{Q}_{i2})^{\top},
\end{equation}
where $\mathbf{Q}_{i1}$ and $\mathbf{Q}_{i2}$ form the fixed input basis, while $\mathbf{Q}_{o1}$ and $\mathbf{Q}_{o2}$ form the trainable output basis parameterized by $\mathbf{M}_{o1}$ and $\mathbf{M}_{o2}$ through the Cayley transform. The diagonal spectral matrix $\mathbf{\Sigma}$ is controlled by the trainable coefficients $\boldsymbol{\sigma}$, whose magnitudes determine the contribution of different basis directions and are regularized to promote a high effective rank.

In practice, the full Kronecker matrices are never explicitly materialized. For $\mathbf{x}=\operatorname{vec}(\mathbf{X})$, a Kronecker transformation can be computed as:
\begin{equation}
(\mathbf{Q}_1\otimes\mathbf{Q}_2)\mathbf{x}
=
\operatorname{vec}
\left(
\mathbf{Q}_2\mathbf{X}\mathbf{Q}_1^{\top}
\right),
\end{equation}
which replaces multiplication by a large Kronecker matrix with two smaller matrix multiplications. Additionally, we initialize $\boldsymbol{\sigma}$ to zero so that $\Delta\mathbf{W}=\mathbf{0}$ initially and enable $\mathcal{L}_{\mathrm{rank}}$ after a warm-up period. The complete training procedure is summarized in Algorithm~\ref{alg:ours}.

\subsection{Parameter and Storage Analysis}

For $\mathbf{W}_0\in\mathbb{R}^{d_o\times d_i}$, LoRA with rank $r$ requires
$r(d_i+d_o)$ trainable parameters and constrains the update rank to at most $r$. In HERA, let $m=\min(d_o,d_i)$. Since the input basis is fixed, the trainable parameters consist only of the $m$ spectral coefficients and the two output-side matrices $\mathbf{M}_{o1}$ and $\mathbf{M}_{o2}$, giving $N_{\mathrm{train}} = m+k^2+\left(d_o/k\right)^2$. Thus, HERA can construct a high-dimensional update without directly parameterizing dense $d_o\times d_i$ matrices or imposing the explicit rank-$r$ constraint of LoRA.

The fixed input factors additionally require
$k^2+(d_i/k)^2$ parameters for storage. Therefore, the total adapter storage is $N_{\mathrm{store}} = m +2k^2 +\left(d_i/k\right)^2 +\left(d_o/k\right)^2$. When all $m$ spectral coefficients are nonzero, the resulting update can attain algebraic rank $m$. Hence, HERA supports high effective rank adaptation while retaining a compact parameterization through Kronecker-structured bases.

\section{Experiments}
\subsection{Datasets and Baselines}
Following previous work \cite{toplora}, we evaluate our method on the Gemma-7B \cite{gemma}, LLaMA-3-8B \cite{llama3}, and Qwen2.5-14B \cite{qwen25} models. We conduct extensive experiments across two primary domains: mathematical and commonsense reasoning. For mathematical reasoning, we utilize a dataset containing 10k training samples and evaluate the models across six sub-tasks: AddSub \cite{addsub}, MultiArith \cite{multiarith}, SingleEq \cite{singleeq}, GSM8K \cite{gsm8k}, AQuA \cite{aqua}, and SVAMP \cite{svamp}. Similarly, for commonsense reasoning, we employ a dataset comprising 170k training samples and assess performance across eight sub-tasks: BoolQ \cite{boolq}, PIQA \cite{piqa}, SIQA \cite{siqa}, HellaSwag \cite{hellaswag}, WinoGrande \cite{winogrande}, ARC-c \cite{arc}, ARC-e \cite{arc}, and OBQA \cite{obqa}. We report accuracy (ACC) as the evaluation metric for all tasks.

\begin{table*}[!t]
\centering
\small
\setlength{\tabcolsep}{2mm}
\begin{tabular}{llcccccccc}
\toprule
& \multicolumn{1}{c}{\multirow{2}{*}{\textbf{Method}}}
& \multicolumn{6}{c}{\textbf{Task Accuracy (\%)}} 
& \multicolumn{2}{c}{\textbf{Overall}} \\
\cmidrule(lr){3-8}
\cmidrule(lr){9-10}
&
& \textbf{AddSub}
& \textbf{MultiArith}
& \textbf{SingleEq}
& \textbf{GSM8K}
& \textbf{AQuA}
& \textbf{SVAMP} 
& \textbf{\#Params}$\downarrow$
& \textbf{Avg}$\uparrow$ \\

\midrule

\multirow{11}{*}{\rotatebox{90}{Gemma-7B}}
& LoRA($r=8$)
& 87.59 & 90.33 & 89.76 & 56.10 & 29.13 & 75.70 
& \underline{4.82M} & 71.44 \\

& LoRA($r=16$)
& 86.84 & 92.83 & 89.57 & 58.15 & 30.71 & 74.90 
& 9.63M & 72.17 \\

& LoRA($r=32$)
& 86.58 & 91.50 & 91.93 & 58.45 & 32.28 & 75.50 
& 19.3M & 72.71 \\

& DoRA($r=16$)
& 87.59 & 94.17 & 91.34 & 58.68 & 27.95 & 75.80 
& 9.98M & 72.59 \\

& MELoRA($r=16$)
& 87.26 & 92.22 & 91.01 & 59.49 & 32.15 & 74.97 
& 9.63M & 72.85 \\

& HydraLoRA($r=8$)
& 87.34 & 92.67 & 90.16 & 58.83 & 27.95 & 75.50
& 11.1M & 72.08 \\

& TopLoRA($r=8$)
& 87.85 & 94.78 & 91.80 & 58.43 & 30.97 & 74.87 
& 6.88M & 73.11 \\

& HiRA($r=16$)
& 87.59 & 93.67 & 90.35 & 58.15 & 25.59 & 74.20 
& 9.63M & 71.59 \\

& RandLoRA($r=64$)
& 87.85 & 94.33 & 91.73 & 59.53 & 26.38 & 76.70 
& 12.6M & 72.75 \\

& KronA($k=256$)
& 88.61 & 93.17 & 91.34 & 57.32 & 27.56 & 73.60  
& 5.52M & 71.93 \\

\cmidrule(lr){2-10}

\cellcolor{white}
& \textbf{HERA}($k=128$)
& 88.61 & 93.50 & 93.70 & 57.16 & 29.53 & 76.20 
& \textbf{1.72M} & \underline{73.12} \\

\cellcolor{white}
& \textbf{HERA}($k=256$)
& 89.87 & 93.67 & 91.93 & 58.98 & 31.89 & 75.00 
& 5.78M & \textbf{73.56} \\

\midrule

\multirow{11}{*}{\rotatebox{90}{LLaMA-3-8B}}
& LoRA($r=8$)
& 82.28 & 87.06 & 91.60 & 55.65 & 24.02 & 68.53 
& \underline{4.72M} & 68.19 \\

& LoRA($r=16$)
& 84.56 & 91.22 & 92.26 & 57.22 & 25.72 & 70.17 
& 9.44M & 70.19 \\

& LoRA($r=32$)
& 87.17 & 93.39 & 93.50 & 57.87 & 26.25 & 71.83 
& 18.9M & 71.67 \\

& DoRA($r=16$)
& 85.95 & 89.67 & 92.62 & 56.52 & 26.19 & 70.40 
& 9.63M & 70.23 \\

& MELoRA($r=16$)
& 85.82 & 87.83 & 91.54 & 55.34 & 24.41 & 71.20 
& 9.44M & 69.36 \\

& HydraLoRA($r=8$)
& 86.08 & 91.00 & 91.14 & 55.50 & 25.98 & 68.10 
& 9.04M & 69.63 \\

& TopLoRA($r=8$)
& 87.34 & 92.83 & 92.91 & 59.21 & 24.02 & 74.70 
& 7.87M & 71.84 \\

& HiRA($r=16$)
& 85.57 & 94.83 & 92.32 & 60.27 & 25.59 & 72.40 
& 9.44M & 71.83 \\

& RandLoRA($r=64$)
& 86.08 & 91.33 & 93.50 & 58.23 & 25.20 & 73.80 
& 9.63M & 71.36 \\

& KronA($k=256$)
& 88.86 & 93.67 & 92.91 & 57.87 & 25.59 & 72.40  
& 6.30M & 71.88 \\

\cmidrule(lr){2-10}

\cellcolor{white}
& \textbf{HERA}($k=128$)
& 88.95 & 91.44 & 94.09 & 57.75 & 25.72 & 73.60 
& \textbf{1.81M} & \underline{71.93} \\

\cellcolor{white}
& \textbf{HERA}($k=256$)
& 90.30 & 93.72 & 93.77 & 59.21 & 27.82 & 75.07 
& 6.50M & \textbf{73.31} \\

\midrule

\multirow{11}{*}{\rotatebox{90}{Qwen2.5-14B}}
& LoRA($r=8$)
& 93.16 & 96.67 & 92.32 & 75.66 & 31.10 & 85.60 
& \underline{8.65M} & 79.09 \\

& LoRA($r=16$)
& 91.90 & 96.33 & 92.91 & 74.37 & 34.65 & 86.40 
& 17.3M & 79.43 \\

& LoRA($r=32$)
& 92.24 & 97.39 & 92.98 & 76.37 & 34.78 & 87.13 
& 34.6M & 80.15 \\

& DoRA($r=16$)
& 92.41 & 96.39 & 92.39 & 75.92 & 36.22 & 86.80 
& 17.6M & 80.02 \\

& MELoRA($r=16$)
& 92.91 & 97.33 & 92.13 & 75.89 & 33.86 & 85.60 
& 17.3M & 79.62 \\

& HydraLoRA($r=8$)
& 92.41 & 96.22 & 92.45 & 76.32 & 36.61 & 86.97 
& 16.4M & 80.16 \\

& TopLoRA($r=8$)
& 91.31 & 97.67 & 93.44 & 77.31 & 35.96 & 87.43 
& 14.6M & \textbf{80.52} \\

& HiRA($r=16$)
& 90.89 & 96.17 & 94.09 & 75.59 & 37.01 & 86.00 
& 17.3M & 79.96 \\

& RandLoRA($r=64$)
& 91.90 & 96.17 & 93.70 & 75.44 & 36.61 & 86.80 
& 21.6M & 80.10 \\

& KronA($k=256$)
& 91.13 & 97.00 & 94.09 & 75.66 & 34.78 & 86.97 
& 9.46M & 79.94 \\

\cmidrule(lr){2-10}

\cellcolor{white}
& \textbf{HERA}($k=128$)
& 92.66 & 96.00 & 93.18 & 75.84 & 36.88 & 86.43 
& \textbf{2.79M} & 80.16 \\

\cellcolor{white}
& \textbf{HERA}($k=256$)
& 93.00 & 97.39 & 92.91 & 75.84 & 35.96 & 87.10 
& 9.80M & \underline{80.37} \\

\bottomrule
\end{tabular}
\caption{
Results on \textbf{Mathematical Reasoning} benchmarks with different backbone models.
The best and second-best overall metrics are \textbf{bolded} and \underline{underlined}.
Results are averaged over three seeds and standard deviations are in the Appendix.
}
\label{tab:math_results}
\end{table*}

We compare our proposed method with several strong PEFT baselines, including LoRA \cite{lora}, DoRA \cite{dora}, MELoRA \cite{melora}, HydraLoRA \cite{hydralora}, TopLoRA \cite{toplora}, HiRA \cite{hira}, RandLoRA \cite{randlora}, and KronA \cite{krona}. Detailed descriptions of these baselines are provided in the Appendix.


\subsection{Implementation Details}
All experiments are optimized using the AdamW optimizer~\cite{adamw} with $\beta_1=0.9$, $\beta_2=0.999$, $\epsilon=10^{-8}$, and no weight decay.  During the training phase, we set the batch size to 16, apply a learning rate warm-up over the first 100 steps, and constrain the maximum sequence length to $256$ tokens. For all PEFT methods, we apply adapters to the query, key, and value projection weights. To ensure a fair comparison across different trainable parameter budgets, we evaluate LoRA baselines with varying rank settings and our method with $k=128$ or $k=256$. The learning rates and $\lambda$ values are reported in the Appendix.

\subsection{Main Results}
 \subsubsection{Mathematical Reasoning Benchmark}
As shown in Table~\ref{tab:math_results}, HERA achieves competitive performance on mathematical reasoning tasks across all three backbone models. Specifically, HERA obtains the best average accuracy on Gemma-7B and LLaMA-3-8B, and the second-best result on Qwen2.5-14B. Compared with representative PEFT baselines, HERA demonstrates a favorable trade-off between performance and parameter efficiency. Notably, even under a substantially smaller trainable parameter budget, HERA still outperforms the majority of baselines. In particular, HERA with only 5.78M and 6.50M trainable parameters outperforms substantially larger LoRA variants on Gemma-7B and LLaMA-3-8B, respectively. These results demonstrate that HERA achieves competitive mathematical reasoning performance with a compact trainable parameter budget.

\begin{table*}[!t]
\centering
\setlength{\tabcolsep}{2mm}
\small
\begin{tabular}{llcccccccccc}
\toprule

& \multicolumn{1}{c}{\multirow{2}{*}{\textbf{Method}}}
& \multicolumn{8}{c}{\textbf{Task Accuracy (\%)}} 
& \multicolumn{2}{c}{\textbf{Overall}} \\

\cmidrule(lr){3-10}
\cmidrule(lr){11-12}

&
& \textbf{BoolQ}
& \textbf{PIQA}
& \textbf{SIQA}
& \textbf{Hella.}
& \textbf{WinoG.}
& \textbf{ARC-c}
& \textbf{ARC-e}
& \textbf{OBQA} 
& \textbf{\#Params}$\downarrow$
& \textbf{Avg}$\uparrow$ \\

\midrule

\multirow{11}{*}{\rotatebox{90}{Gemma-7B}}
& LoRA($r=8$)
& 70.15 & 88.96 & 78.05 & 94.08 & 89.82 & 83.96 & 94.02 & 88.60 
& \underline{4.82M} & 85.95 \\

& LoRA($r=16$)
& 75.17 & 88.74 & 77.58 & 95.21 & 89.11 & 84.73 & 92.93 & 88.00 
& 9.63M & 86.43 \\

& LoRA($r=32$)
& 74.34 & 89.72 & 78.10 & 95.77 & 88.95 & 84.73 & 94.11 & 87.20 
& 19.3M & 86.61 \\

& DoRA($r=16$)
& 73.49 & 90.44 & 79.19 & 95.03 & 90.00 & 84.73 & 93.79 & 88.67 
& 9.98M & 86.92 \\

& MELoRA($r=16$)
& 73.49 & 89.50 & 79.99 & 94.60 & 89.90 & 84.30 & 93.18 & 89.40 
& 9.63M & 86.79 \\

& HydraLoRA($r=8$)
& 72.14 & 89.21 & 81.30 & 95.11 & 89.45 & 85.32 & 94.56 & 89.00 
& 11.1M & 87.01 \\

& TopLoRA($r=8$)
& 75.20 & 90.15 & 82.80 & 95.94 & 90.92 & 85.67 & 95.12 & 88.00 
& 6.88M & \underline{87.97} \\

& HiRA($r=16$)
& 73.82 & 89.17 & 79.38 & 95.25 & 89.66 & 84.47 & 93.18 & 88.20 
& 9.63M & 86.64 \\

& RandLoRA($r=64$)
& 70.34 & 87.70 & 77.28 & 93.80 & 89.19 & 82.08 & 93.43 & 86.60 
& 12.6M & 85.05 \\

& KronA($k=256$)
& 70.55 & 90.81 & 79.19 & 93.59 & 89.11 & 84.30 & 93.72 & 88.07 
& 5.52M & 86.17 \\

\cmidrule(lr){2-12}

& \textbf{HERA}($k=128$)
& 73.64 & 91.08 & 82.45 & 94.88 & 90.13 & 85.24 & 94.23 & 90.00 
& \textbf{1.72M} & 87.71 \\

& \textbf{HERA}($k=256$)
& 75.02 & 90.64 & 83.83 & 95.28 & 89.98 & 86.26 & 94.99 & 90.40 
& 5.78M & \textbf{88.30} \\

\midrule

\multirow{11}{*}{\rotatebox{90}{LLaMA-3-8B}}
& LoRA($r=8$)
& 73.17 & 89.34 & 80.64 & 93.22 & 87.42 & 80.20 & 92.51 & 87.13 
& \underline{4.72M} & 85.45 \\

& LoRA($r=16$)
& 73.54 & 89.50 & 81.18 & 94.18 & 88.00 & 81.11 & 93.15 & 88.53 
& 9.44M & 86.15 \\

& LoRA($r=32$)
& 73.87 & 90.01 & 82.09 & 94.95 & 88.37 & 82.20 & 93.57 & 88.73 
& 18.9M & \underline{86.72} \\

& DoRA($r=16$)
& 73.85 & 88.79 & 81.83 & 94.35 & 89.11 & 81.48 & 93.56 & 88.20 
& 9.63M & 86.40 \\

& MELoRA($r=16$)
& 73.59 & 89.77 & 81.85 & 94.84 & 88.29 & 82.00 & 93.06 & 88.93 
& 9.44M & 86.54 \\

& HydraLoRA($r=8$)
& 72.66 & 89.39 & 80.96 & 93.84 & 87.53 & 81.14 & 92.85 & 88.20 
& 9.04M & 85.82 \\

& TopLoRA($r=8$)
& 73.52 & 89.50 & 82.09 & 94.42 & 87.92 & 81.74 & 93.73 & 89.80 
& 7.87M & 86.59 \\

& HiRA($r=16$)
& 73.87 & 90.32 & 81.83 & 94.31 & 88.95 & 82.03 & 93.10 & 88.83 
& 9.44M & 86.66 \\

& RandLoRA($r=64$)
& 73.85 & 89.17 & 82.80 & 94.42 & 88.63 & 81.91 & 92.34 & 89.20 
& 9.63M & 86.54 \\

& KronA($k=256$)
& 73.03 & 88.47 & 82.19 & 94.04 & 88.00 & 81.14 & 92.76 & 88.40 
& 6.30M & 86.00 \\

\cmidrule(lr){2-12}

& \textbf{HERA}($k=128$)
& 74.13 & 89.23 & 82.04 & 94.46 & 88.32 & 81.66 & 92.26 & 87.60 
& \textbf{1.81M} & 86.21 \\

& \textbf{HERA}($k=256$)
& 74.01 & 89.83 & 82.96 & 94.66 & 88.32 & 82.85 & 93.22 & 88.60 
& 6.50M & \textbf{86.81} \\

\midrule

\multirow{11}{*}{\rotatebox{90}{Qwen2.5-14B}}
& LoRA($r=8$)
& 75.99 & 93.80 & 84.34 & 96.39 & 92.34 & 94.03 & 98.06 & 95.00 
& \underline{8.65M} & 91.24 \\

& LoRA($r=16$)
& 76.15 & 93.74 & 84.44 & 96.87 & 92.50 & 94.20 & 98.36 & 95.80 
& 17.3M & 91.51 \\

& LoRA($r=32$)
& 76.70 & 93.91 & 84.90 & 96.91 & 92.42 & 94.62 & 98.23 & 95.80 
& 34.6M & 91.69 \\

& DoRA($r=16$)
& 76.68 & 93.76 & 84.72 & 96.97 & 92.45 & 94.48 & 98.20 & 95.67 
& 17.6M & 91.62 \\

& MELoRA($r=16$)
& 76.97 & 93.89 & 84.90 & 97.12 & 91.95 & 94.62 & 98.06 & 96.33 
& 17.3M & \underline{91.73} \\

& HydraLoRA($r=8$)
& 76.70 & 93.42 & 84.54 & 96.74 & 92.74 & 94.11 & 98.11 & 95.80 
& 16.4M & 91.52 \\

& TopLoRA($r=8$)
& 77.09 & 93.63 & 84.80 & 97.11 & 93.29 & 93.94 & 98.36 & 96.60 
& 14.6M & \textbf{91.85} \\

& HiRA($r=16$)
& 76.71 & 93.36 & 84.92 & 97.32 & 92.45 & 93.86 & 97.90 & 96.00 
& 17.3M & 91.57 \\

& RandLoRA($r=64$)
& 77.92 & 93.58 & 84.90 & 97.00 & 92.11 & 92.49 & 97.77 & 94.20 
& 21.6M & 91.25 \\

& KronA($k=256$)
& 77.49 & 93.74 & 84.54 & 96.39 & 92.03 & 93.94 & 98.06 & 95.40 
& 9.46M & 91.45 \\

\cmidrule(lr){2-12}

& \textbf{HERA}($k=128$)
& 77.09 & 93.80 & 84.49 & 96.74 & 91.87 & 93.69 & 97.90 & 95.60 
& \textbf{2.79M} & 91.40 \\

& \textbf{HERA}($k=256$)
& 77.83 & 93.80 & 85.31 & 96.91 & 92.11 & 93.69 & 98.11 & 96.00 
& 9.80M & 91.72 \\

\bottomrule
\end{tabular}

\caption{
Results on \textbf{Commonsense Reasoning} benchmarks with different backbone models.
The best and second-best overall metrics are \textbf{bolded} and \underline{underlined}.
Results are averaged over three seeds and standard deviations are in the Appendix.
}
\label{tab:commonsense_results}

\end{table*}

\subsubsection{Commonsense Reasoning Benchmark}

Table~\ref{tab:commonsense_results} further evaluates different PEFT methods on commonsense reasoning tasks. Overall, HERA achieves competitive performance across the three backbone models while using fewer trainable parameters than most baselines. Specifically, it achieves the best average accuracy on Gemma-7B and LLaMA-3-8B and remains among the top-performing methods on Qwen2.5-14B. Although the performance gains are less than those on mathematical reasoning tasks, these results show that HERA can maintain competitive commonsense reasoning performance under a compact parameter budget, demonstrating its applicability across different reasoning scenarios.

\subsection{Ablation Study}
Table~\ref{tab:ablation} evaluates the contribution of different components in HERA. Here, \textbf{Frozen} indicates that the corresponding module is kept fixed during training. Our default setting freezes the input basis $\mathbf{V}$ and jointly trains the output basis $\mathbf{U}$ and spectral coefficients, achieving the best overall performance. Training the input basis instead, training both bases, or freezing both $\mathbf{U}$ and $\mathbf{V}$ all lead to performance degradation, supporting our asymmetric design of fixing the input basis while adapting the output basis. This suggests that selectively adapting the output basis is sufficient to provide effective update flexibility. Removing $\mathcal{L}_{\mathrm{rank}}$ also decreases performance, showing the benefit of encouraging a more balanced spectral distribution. Finally, replacing the orthogonal basis with random matrices results in a substantial drop, further validating the importance of the orthogonal structure.

\begin{table*}[!t]
\centering
\setlength{\tabcolsep}{2mm}
\small

\begin{tabular}{lcccccccc}
\toprule
\multirow{2}{*}{\textbf{Variant}}
& \multicolumn{2}{c}{\textbf{Overall}}
& \multicolumn{6}{c}{\textbf{Task Accuracy (\%)}} \\
\cmidrule(lr){2-3}
\cmidrule(lr){4-9}
& \textbf{Avg}$\uparrow$
& $\boldsymbol{\Delta}$\textbf{Avg}
& \textbf{AddSub}
& \textbf{MultiArith}
& \textbf{SingleEq}
& \textbf{GSM8K}
& \textbf{AQuA}
& \textbf{SVAMP} \\
\midrule

\textbf{HERA}
& \textbf{73.12}
& --
& 88.61
& 93.50
& 93.70
& 57.16
& 29.53
& 76.20 \\

\cmidrule(lr){1-9}

Frozen $\mathbf{U}, \mathbf{V}$
& 69.21
& $-3.91$
& 87.34
& 87.83
& 92.13
& 53.90
& 26.38
& 67.70 \\

Frozen $\mathbf{U}$, train $\mathbf{V}$
& 71.55
& $-1.57$
& 88.86
& 90.21
& 93.65
& 57.56
& 25.98
& 73.05 \\

Train $\mathbf{U}, \mathbf{V}$
& 72.27
& $-0.85$
& 89.11
& 92.33
& 93.31
& 58.07
& 25.98
& 74.80 \\

w/o $\mathcal{L}_{\mathrm{rank}}$
& 71.96
& $-1.16$
& 88.35
& 93.33
& 92.72
& 58.07
& 26.38
& 72.90 \\

w/o orthogonal matrix
& 67.51
& $-5.61$
& 82.03
& 89.00
& 88.98
& 57.01
& 22.83
& 65.20 \\

\bottomrule
\end{tabular}

\caption{
Ablation studies of HERA with $k=128$ on mathematical reasoning benchmarks using Gemma-7B.
$\Delta$Avg denotes the average accuracy change relative to the complete HERA configuration.
}
\label{tab:ablation}

\end{table*}

\begin{figure*}[t]
    \centering
    \includegraphics[width=\linewidth]{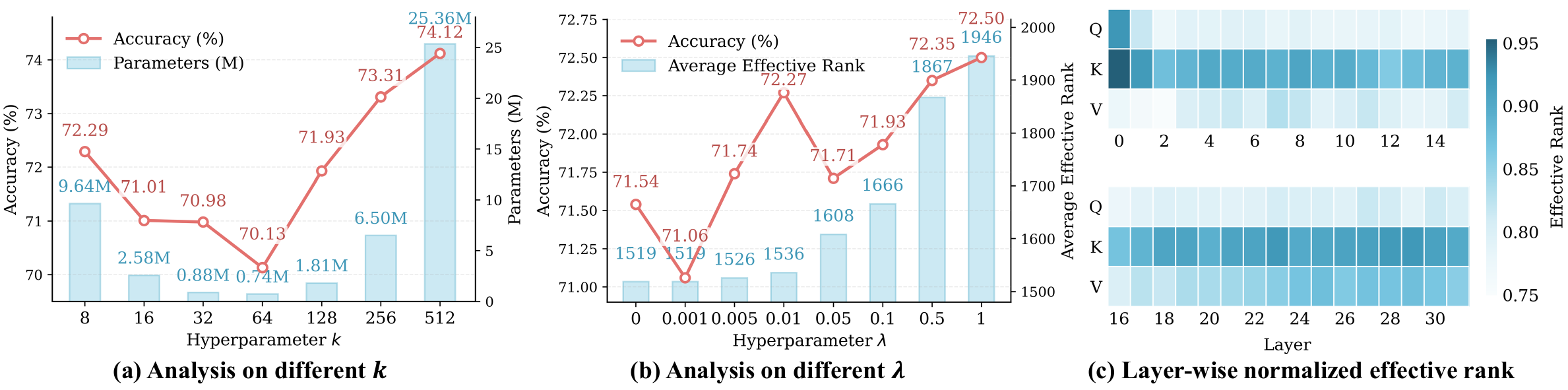}
    \caption{
    Hyperparameter sensitivity and effective-rank analysis of HERA on mathematical reasoning task using LLaMA-3-8B.
    }
    \label{fig:hyper}
\end{figure*}

\subsection{Hyperparameter Analysis}

We further analyze the sensitivity to $k$ and $\lambda$ in Figures~\ref{fig:hyper}(a) and (b). In our method, the output orthogonal matrix is represented by the Kronecker product of two smaller orthogonal matrices. As a result, the trainable parameter count varies with $k$ and reaches its minimum at an intermediate value. Notably, with only $0.74$M trainable parameters, our method achieves performance comparable to LoRA $(r=16)$ with $9.44$M parameters, demonstrating substantially higher parameter efficiency. For $\lambda$, increasing its value generally leads to a higher average effective rank. Although accuracy fluctuates as the effective rank increases, it exhibits an overall upward trend. These observations suggest that effective rank and trainable parameter count may jointly influence adaptation performance.


\begin{table}[t]
\centering
\setlength{\tabcolsep}{2mm}
\small

\begin{tabular}{llcc}
\toprule
\textbf{Method} & \textbf{Config.} & \textbf{Memory (GB)} & \textbf{Time (min)} \\
\midrule
LoRA     & $r=16$  & 57.4 & 10.0 \\
TopLoRA  & $r=8$   & 57.9 & 10.0 \\
RandLoRA & $r=64$  & 59.4 & 11.5 \\
HiRA     & $r=16$  & 59.7 & 11.0 \\
HERA     & $k=128$ & 57.1 & 11.0 \\
HERA     & $k=256$ & 57.2 & 12.0 \\
\bottomrule
\end{tabular}

\caption{Memory and training time on mathematical reasoning tasks based on Gemma-7B using an A800 GPU.}
\label{tab:efficiency}
\end{table}

\subsection{Visualization of the Effective Rank}

To further analyze the update capacity of HERA, we visualize the effective rank of the learned updates across different layers. We compute the effective rank as $\mathrm{erank}(\Delta\mathbf{W})=\exp(-\sum_i p_i\log p_i)$, where $p_i$ is the normalized singular-value distribution defined in Eq.~(\ref{eq:p}). For visualization, we further normalize the effective rank by the maximum possible rank of each projection matrix, yielding a ratio in $[0,1]$, where a value closer to $1$ indicates that the learned update approaches full-rank utilization. As shown in Figure~\ref{fig:hyper}(c), HERA consistently achieves substantially higher normalized effective ranks across layers. This indicates that HERA exploits a much richer set of update directions, rather than being restricted to the narrow low-rank subspace imposed by standard LoRA with ranks such as $r=16$ or $r=32$. Such broader utilization of the available update directions is consistent with the observed gains on reasoning tasks.

\subsection{Memory and Efficiency Analysis}
Table~\ref{tab:efficiency} compares the memory consumption and training time of different PEFT methods. Compared with high-rank alternatives such as RandLoRA and HiRA, HERA requires less GPU memory, while introducing only a moderate increase in training time, which remains acceptable in practice. Moreover, unlike TopLoRA, HERA and the other methods considered here allow the learned update $\Delta\mathbf{W}$ to be merged into the pretrained weights after training, avoiding additional computational overhead during inference. Overall, HERA achieves a balance among memory consumption, training efficiency, and inference cost.

\section{Conclusion}

In this paper, we propose a PEFT method, HERA, which enhances the expressive capacity of model updates through two key designs. First, HERA introduces a Kronecker-structured orthogonal parameterization for the input and output bases, enabling compact modeling of update directions. Based on this formulation, HERA adopts an asymmetric optimization strategy that keeps the input basis fixed while jointly optimizing the output basis and spectral coefficients. Second, HERA promotes high effective rank updates through effective-rank regularization, encouraging a more balanced use of available update directions. Extensive experiments across multiple tasks demonstrate that HERA achieves strong performance across different model families and scales. In future work, we plan to explore integrating HERA with quantization-based techniques to further reduce memory consumption and improve the efficiency of adaptation.

\section*{Acknowledgments}
This work was supported by National Natural Science Foundation of China (No. 62676068), the Strategic Priority Research Program of the Chinese Academy of Sciences (No. XDA0490301), Liaoning Binhai Laboratory Project (No. LBLF-2023-01), Xiaomi Young Talents Program, and the Interdisciplinary Institute of Smart Molecular Engineering, Dalian University of Technology. We also would like to thank Shanghai ModAgent Homing Technology Co., Ltd for providing inclusive computing power and technical support.

\bibliography{aaai2027}

@misc{DBLP:journals/corr/abs-2601-03267,
  author       = {OpenAI},
  title        = {OpenAI {GPT-5} System Card},
  year         = {2026},
  archivePrefix= {arXiv},
  eprint       = {2601.03267},
}

@misc{DBLP:journals/corr/abs-2505-09388,
  author       = {Qwen Team},
  title        = {Qwen3 Technical Report},
  year         = {2025},
  archivePrefix= {arXiv},
  eprint       = {2505.09388},
}

@article{DBLP:journals/tmlr/HanGL0Z24,
  author       = {Zeyu Han and
                  Chao Gao and
                  Jinyang Liu and
                  Jeff Zhang and
                  Sai Qian Zhang},
  title        = {Parameter-Efficient Fine-Tuning for Large Models: {A} Comprehensive
                  Survey},
  journal      = {Transactions on Machine Learning Research},
  volume       = {2024},
  year         = {2024},
}

@article{DBLP:journals/natmi/DingQYWYSHCCCYZWLZCLTLS23,
  author       = {Ning Ding and
                  Yujia Qin and
                  Guang Yang and
                  Fuchao Wei and
                  Zonghan Yang and
                  Yusheng Su and
                  Shengding Hu and
                  Yulin Chen and
                  Chi{-}Min Chan and
                  Weize Chen and
                  Jing Yi and
                  Weilin Zhao and
                  Xiaozhi Wang and
                  Zhiyuan Liu and
                  Hai{-}Tao Zheng and
                  Jianfei Chen and
                  Yang Liu and
                  Jie Tang and
                  Juanzi Li and
                  Maosong Sun},
  title        = {Parameter-efficient fine-tuning of large-scale pre-trained language
                  models},
  journal      = {Nature Machine Intelligence},
  volume       = {5},
  number       = {3},
  pages        = {220--235},
  year         = {2023},
}

@inproceedings{lora,
  author       = {Edward J. Hu and
                  Yelong Shen and
                  Phillip Wallis and
                  Zeyuan Allen{-}Zhu and
                  Yuanzhi Li and
                  Shean Wang and
                  Lu Wang and
                  Weizhu Chen},
  title        = {LoRA: Low-Rank Adaptation of Large Language Models},
  booktitle    = {International Conference on Learning Representations (ICLR)},
  year         = {2022},
}

@inproceedings{hira,
  author       = {Qiushi Huang and
                  Tom Ko and
                  Zhan Zhuang and
                  Lilian Tang and
                  Yu Zhang},
  title        = {HiRA: Parameter-Efficient Hadamard High-Rank Adaptation for Large
                  Language Models},
  booktitle    = {International Conference on Learning Representations (ICLR)},
  year         = {2025},
}

@inproceedings{randlora,
  author       = {Paul Albert and
                  Frederic Z. Zhang and
                  Hemanth Saratchandran and
                  Cristian Rodriguez Opazo and
                  Anton van den Hengel and
                  Ehsan Abbasnejad},
  title        = {RandLoRA: Full rank parameter-efficient fine-tuning of large models},
  booktitle    = {International Conference on Learning Representations (ICLR)},
  year         = {2025},
}

@inproceedings{melora,
  author       = {Pengjie Ren and
                  Chengshun Shi and
                  Shiguang Wu and
                  Mengqi Zhang and
                  Zhaochun Ren and
                  Maarten de Rijke and
                  Zhumin Chen and
                  Jiahuan Pei},
  editor       = {Lun{-}Wei Ku and
                  Andre Martins and
                  Vivek Srikumar},
  title        = {MELoRA: Mini-Ensemble Low-Rank Adapters for Parameter-Efficient Fine-Tuning},
  booktitle    = {Annual Meeting of the Association for Computational Linguistics (ACL)},
  pages        = {3052--3064},
  publisher    = {Association for Computational Linguistics},
  year         = {2024},
}

@misc{lorafa,
  author       = {Longteng Zhang and
                  Lin Zhang and
                  Shaohuai Shi and
                  Xiaowen Chu and
                  Bo Li},
  title        = {LoRA-FA: Memory-efficient Low-rank Adaptation for Large Language Models
                  Fine-tuning},
  eprint       = {2308.03303},
  archivePrefix= {arXiv},
  year         = {2023},
}

@inproceedings{asymmetryloRA,
  author       = {Jiacheng Zhu and
                  Kristjan H. Greenewald and
                  Kimia Nadjahi and
                  Haitz S{\'{a}}ez de Oc{\'{a}}riz Borde and
                  Rickard Br{\"{u}}el Gabrielsson and
                  Leshem Choshen and
                  Marzyeh Ghassemi and
                  Mikhail Yurochkin and
                  Justin Solomon},
  title        = {Asymmetry in Low-Rank Adapters of Foundation Models},
  booktitle    = {International Conference on Machine Learning (ICML)},
  pages        = {62369--62385},
  year         = {2024},
}

@inproceedings{bitfit,
  author       = {Elad Ben Zaken and
                  Yoav Goldberg and
                  Shauli Ravfogel},
  title        = {BitFit: Simple Parameter-efficient Fine-tuning for Transformer-based
                  Masked Language-models},
  booktitle    = {Annual Meeting of the Association for Computational Linguistics (ACL)},
  pages        = {1--9},
  year         = {2022}
}

@inproceedings{fishermask,
  author       = {Yi{-}Lin Sung and
                  Varun Nair and
                  Colin Raffel},
  title        = {Training Neural Networks with Fixed Sparse Masks},
  booktitle    = {Conference on Neural Information Processing Systems (NeurIPS)},
  pages        = {24193--24205},
  year         = {2021}
}

@inproceedings{prompt/tuning,
  author       = {Brian Lester and
                  Rami Al{-}Rfou and
                  Noah Constant},
  title        = {The Power of Scale for Parameter-Efficient Prompt Tuning},
  booktitle    = {Conference on Empirical Methods in Natural Language Processing (EMNLP)},
  pages        = {3045--3059},
  year         = {2021}
}

@inproceedings{prefix/tuning,
  author       = {Xiang Lisa Li and
                  Percy Liang},
  title        = {Prefix-Tuning: Optimizing Continuous Prompts for Generation},
  booktitle    = {Annual Meeting of the Association for Computational Linguistics (ACL)},
  pages        = {4582--4597},
  year         = {2021}
}

@misc{p-tuning,
  author       = {Xiao Liu and
                  Yanan Zheng and
                  Zhengxiao Du and
                  Ming Ding and
                  Yujie Qian and
                  Zhilin Yang and
                  Jie Tang},
  title        = {{GPT} Understands, Too},
  eprint       = {2103.10385},
  archivePrefix= {arXiv},
  year         = {2021},
}

@inproceedings{sadapter,
  author       = {Neil Houlsby and
                  Andrei Giurgiu and
                  Stanislaw Jastrzebski and
                  Bruna Morrone and
                  Quentin de Laroussilhe and
                  Andrea Gesmundo and
                  Mona Attariyan and
                  Sylvain Gelly},
  title        = {Parameter-Efficient Transfer Learning for {NLP}},
  booktitle    = {International Conference on Machine Learning (ICML)},
  pages        = {2790--2799},
  year         = {2019}
}

@inproceedings{padapter,
  author       = {Junxian He and
                  Chunting Zhou and
                  Xuezhe Ma and
                  Taylor Berg{-}Kirkpatrick and
                  Graham Neubig},
  title        = {Towards a Unified View of Parameter-Efficient Transfer Learning},
  booktitle    = {International Conference on Learning Representations (ICLR)},
  year         = {2022}
}

@inproceedings{adapterdrop,
  author       = {Andreas R{\"{u}}ckl{\'{e}} and
                  Gregor Geigle and
                  Max Glockner and
                  Tilman Beck and
                  Jonas Pfeiffer and
                  Nils Reimers and
                  Iryna Gurevych},
  title        = {AdapterDrop: On the Efficiency of Adapters in Transformers},
  booktitle    = {Conference on Empirical Methods in Natural Language Processing (EMNLP)},
  pages        = {7930--7946},
  year         = {2021}
}

@inproceedings{dora,
  author       = {Shih{-}Yang Liu and
                  Chien{-}Yi Wang and
                  Hongxu Yin and
                  Pavlo Molchanov and
                  Yu{-}Chiang Frank Wang and
                  Kwang{-}Ting Cheng and
                  Min{-}Hung Chen},
  title        = {DoRA: Weight-Decomposed Low-Rank Adaptation},
  booktitle    = {International Conference on Machine Learning (ICML)},
  pages        = {32100--32121},
  year         = {2024},
}

@inproceedings{lora-pro,
  author       = {Zhengbo Wang and
                  Jian Liang and
                  Ran He and
                  Zilei Wang and
                  Tieniu Tan},
  title        = {LoRA-Pro: Are Low-Rank Adapters Properly Optimized?},
  booktitle    = {International Conference on Learning Representations (ICLR)},
  year         = {2025},
}

@inproceedings{oft,
  author       = {Zeju Qiu and
                  Weiyang Liu and
                  Haiwen Feng and
                  Yuxuan Xue and
                  Yao Feng and
                  Zhen Liu and
                  Dan Zhang and
                  Adrian Weller and
                  Bernhard Sch{\"{o}}lkopf},
  title        = {Controlling Text-to-Image Diffusion by Orthogonal Finetuning},
  booktitle    = {Conference on Neural Information Processing Systems (NeurIPS)},
  year         = {2023},
}

@misc{mora,
  author       = {Ting Jiang and
                  Shaohan Huang and
                  Shengyue Luo and
                  Zihan Zhang and
                  Haizhen Huang and
                  Furu Wei and
                  Weiwei Deng and
                  Feng Sun and
                  Qi Zhang and
                  Deqing Wang and
                  Fuzhen Zhuang},
  title        = {MoRA: High-Rank Updating for Parameter-Efficient Fine-Tuning},
  eprint       = {2405.12130},
  archivePrefix= {arXiv},
  year         = {2024},
}

@inproceedings{toplora,
  author       = {Shiwei Li and
                  Xiandi Luo and
                  Haozhao Wang and
                  Xing Tang and
                  Ziqiang Cui and
                  Dugang Liu and
                  Yuhua Li and
                  Xiuqiang He and
                  Ruixuan Li},
  title        = {Beyond Higher Rank: Token-wise Input-Output Projections for Efficient
                  Low-Rank Adaptation},
  booktitle    = {Conference on Neural Information Processing Systems (NeurIPS)},
  year         = {2025},
}

@inproceedings{hydralora,
  author       = {Chunlin Tian and
                  Zhan Shi and
                  Zhijiang Guo and
                  Li Li and
                  Cheng{-}Zhong Xu},
  title        = {HydraLoRA: An Asymmetric LoRA Architecture for Efficient Fine-Tuning},
  booktitle    = {Conference on Neural Information Processing Systems (NeurIPS)},
  year         = {2024},
}

@misc{gemma,
  author       = {Gemma Team},
  title        = {Gemma: Open Models Based on Gemini Research and Technology},
  eprint       = {2403.08295},
  archivePrefix= {arXiv},
  year         = {2024},
}

@misc{llama3,
  author       = {Llama Team},
  title        = {The Llama 3 Herd of Models},
  eprint       = {2407.21783},
  archivePrefix= {arXiv},
  year         = {2024},
}

@misc{qwen25,
  author       = {An Yang and
                  Baosong Yang and
                  Beichen Zhang and
                  Binyuan Hui and
                  Bo Zheng and
                  Bowen Yu and
                  Chengyuan Li and
                  Dayiheng Liu and
                  Fei Huang and
                  Haoran Wei and
                  Huan Lin and
                  Jian Yang and
                  Jianhong Tu and
                  Jianwei Zhang and
                  Jianxin Yang and
                  Jiaxi Yang and
                  Jingren Zhou and
                  Junyang Lin and
                  Kai Dang and
                  Keming Lu and
                  Keqin Bao and
                  Kexin Yang and
                  Le Yu and
                  Mei Li and
                  Mingfeng Xue and
                  Pei Zhang and
                  Qin Zhu and
                  Rui Men and
                  Runji Lin and
                  Tianhao Li and
                  Tingyu Xia and
                  Xingzhang Ren and
                  Xuancheng Ren and
                  Yang Fan and
                  Yang Su and
                  Yichang Zhang and
                  Yu Wan and
                  Yuqiong Liu and
                  Zeyu Cui and
                  Zhenru Zhang and
                  Zihan Qiu},
  title        = {Qwen2.5 Technical Report},
  eprint       = {2412.15115},
  archivePrefix= {arXiv},
  year         = {2024},
}

@misc{gsm8k,
  author       = {Karl Cobbe and
                  Vineet Kosaraju and
                  Mohammad Bavarian and
                  Mark Chen and
                  Heewoo Jun and
                  Lukasz Kaiser and
                  Matthias Plappert and
                  Jerry Tworek and
                  Jacob Hilton and
                  Reiichiro Nakano and
                  Christopher Hesse and
                  John Schulman},
  title        = {Training Verifiers to Solve Math Word Problems},
  eprint       = {2110.14168},
  archivePrefix= {arXiv},
  year         = {2021},
}

@inproceedings{svamp,
  author       = {Arkil Patel and
                  Satwik Bhattamishra and
                  Navin Goyal},
  title        = {Are {NLP} Models really able to Solve Simple Math Word Problems?},
  booktitle    = {North American Chapter of the Association for Computational Linguistics (NAACL)},
  pages        = {2080--2094},
  year         = {2021},
}

@inproceedings{multiarith,
  author       = {Subhro Roy and
                  Dan Roth},
  title        = {Solving General Arithmetic Word Problems},
  booktitle    = {Conference on Empirical Methods in Natural Language Processing (EMNLP)},
  pages        = {1743--1752},
  year         = {2015},
}

@inproceedings{addsub,
  author       = {Mohammad Javad Hosseini and
                  Hannaneh Hajishirzi and
                  Oren Etzioni and
                  Nate Kushman},
  title        = {Learning to Solve Arithmetic Word Problems with Verb Categorization},
  booktitle    = {Conference on Empirical Methods in Natural Language Processing (EMNLP)},
  pages        = {523--533},
  year         = {2014},
}

@inproceedings{aqua,
  author       = {Wang Ling and
                  Dani Yogatama and
                  Chris Dyer and
                  Phil Blunsom},
  title        = {Program Induction by Rationale Generation: Learning to Solve and Explain
                  Algebraic Word Problems},
  booktitle    = {Annual Meeting of the Association for Computational Linguistics (ACL)},
  pages        = {158--167},
  year         = {2017},
}

@article{singleeq,
  author       = {Rik Koncel{-}Kedziorski and
                  Hannaneh Hajishirzi and
                  Ashish Sabharwal and
                  Oren Etzioni and
                  Siena Dumas Ang},
  title        = {Parsing Algebraic Word Problems into Equations},
  journal      = {Transactions of the Association for Computational Linguistics},
  volume       = {3},
  pages        = {585--597},
  year         = {2015},
}

@inproceedings{boolq,
  author       = {Christopher Clark and
                  Kenton Lee and
                  Ming{-}Wei Chang and
                  Tom Kwiatkowski and
                  Michael Collins and
                  Kristina Toutanova},
  title        = {BoolQ: Exploring the Surprising Difficulty of Natural Yes/No Questions},
  booktitle    = {North American Chapter of the Association for Computational Linguistics (NAACL)},
  pages        = {2924--2936},
  year         = {2019},
}

@inproceedings{piqa,
  author       = {Yonatan Bisk and
                  Rowan Zellers and
                  Ronan Le Bras and
                  Jianfeng Gao and
                  Yejin Choi},
  title        = {{PIQA:} Reasoning about Physical Commonsense in Natural Language},
  booktitle    = {AAAI Conference on Artificial Intelligence (AAAI)},
  pages        = {7432--7439},
  year         = {2020},
}

@misc{siqa,
  author       = {Maarten Sap and
                  Hannah Rashkin and
                  Derek Chen and
                  Ronan Le Bras and
                  Yejin Choi},
  title        = {SocialIQA: Commonsense Reasoning about Social Interactions},
  eprint       = {1904.09728},
  archivePrefix= {arXiv},
  year         = {2019},
}

@inproceedings{winogrande,
  author       = {Keisuke Sakaguchi and
                  Ronan Le Bras and
                  Chandra Bhagavatula and
                  Yejin Choi},
  title        = {WinoGrande: An Adversarial Winograd Schema Challenge at Scale},
  booktitle    = {AAAI Conference on Artificial Intelligence (AAAI)},
  pages        = {8732--8740},
  year         = {2020},
}

@misc{arc,
  author       = {Peter Clark and
                  Isaac Cowhey and
                  Oren Etzioni and
                  Tushar Khot and
                  Ashish Sabharwal and
                  Carissa Schoenick and
                  Oyvind Tafjord},
  title        = {Think you have Solved Question Answering? Try ARC, the {AI2} Reasoning
                  Challenge},
  eprint       = {1803.05457},
  archivePrefix= {arXiv},
  year         = {2018},
}

@inproceedings{hellaswag,
  author       = {Rowan Zellers and
                  Ari Holtzman and
                  Yonatan Bisk and
                  Ali Farhadi and
                  Yejin Choi},
  title        = {HellaSwag: Can a Machine Really Finish Your Sentence?},
  booktitle    = {Annual Meeting of the Association for Computational Linguistics (ACL)},
  pages        = {4791--4800},
  year         = {2019},
}

@inproceedings{obqa,
  author       = {Todor Mihaylov and
                  Peter Clark and
                  Tushar Khot and
                  Ashish Sabharwal},
  title        = {Can a Suit of Armor Conduct Electricity? {A} New Dataset for Open
                  Book Question Answering},
  booktitle    = {Conference on Empirical Methods in Natural Language Processing (EMNLP)},
  pages        = {2381--2391},
  year         = {2018},
}

@inproceedings{adamw,
  author       = {Ilya Loshchilov and
                  Frank Hutter},
  title        = {Decoupled Weight Decay Regularization},
  booktitle    = {International Conference on Learning Representations (ICLR)},
  year         = {2019},
}

@misc{krona,
  author       = {Ali Edalati and
                  Marzieh S. Tahaei and
                  Ivan Kobyzev and
                  Vahid Partovi Nia and
                  James J. Clark and
                  Mehdi Rezagholizadeh},
  title        = {KronA: Parameter Efficient Tuning with Kronecker Adapter},
  eprint       = {2212.10650},
  archivePrefix= {arXiv},
  year         = {2022},
}

@inproceedings{llmadapters,
  author       = {Zhiqiang Hu and
                  Lei Wang and
                  Yihuai Lan and
                  Wanyu Xu and
                  Ee{-}Peng Lim and
                  Lidong Bing and
                  Xing Xu and
                  Soujanya Poria and
                  Roy Ka{-}Wei Lee},
  title        = {LLM-Adapters: An Adapter Family for Parameter-Efficient Fine-Tuning
                  of Large Language Models},
  booktitle    = {Conference on Empirical Methods in Natural Language Processing (EMNLP)},
  pages        = {5254--5276},
  year         = {2023},
}

@misc{dude,
  author       = {Jialong Han and
                  Si Zhang and
                  Ke Zhang},
  title        = {Dual Decomposition of Weights and Singular Value Low Rank Adaptation},
  archivePrefix= {arXiv},
  eprint       = {2505.14367},
  year         = {2025},
}

\appendix
\setcounter{secnumdepth}{2}

\section{Datasets}
\label{app:datasets}

We evaluate our method across two distinct domains: mathematical reasoning and commonsense reasoning. For each domain, we utilize a unified training dataset for parameter-efficient adaptation, and subsequently evaluate the adapted models on multiple downstream benchmarks without any further task-specific training. We adopt accuracy (ACC) as the evaluation metric for all tasks. The detailed configurations of the training and evaluation datasets are described below.





\subsection{Mathematical Reasoning}
\label{app:math_datasets}

For mathematical reasoning, we employ the \texttt{Math10K} dataset \cite{llmadapters} to adapt the models. Following the training phase, we directly evaluate the performance of the adapted models on the official test splits of six widely-used mathematical reasoning benchmarks: AddSub, MultiArith, SingleEq, GSM8K, AQuA, and SVAMP. Crucially, no additional task-specific fine-tuning or prompt engineering is performed on these evaluation benchmarks. The testing paradigm covers both in-distribution and out-of-distribution evaluation scenarios to thoroughly stress-test the structural generalization of the adapter parameters. Table~\ref{tab:math_dataset_statistics} summarizes the comprehensive statistics and evaluation settings for mathematical reasoning. 

\begin{table*}[!t]
\centering
\small
\setlength{\tabcolsep}{2mm}

\begin{tabular}{llcccccccc}
\toprule[1pt]
\textbf{Model} 
& \textbf{Method} 
& \textbf{\#Params} 
& \textbf{AddSub} 
& \textbf{MultiArith} 
& \textbf{SingleEq} 
& \textbf{GSM8K} 
& \textbf{AQuA} 
& \textbf{SVAMP} 
& \textbf{Avg} \\
\midrule

\multirow{2}{*}{\textbf{Gemma-7B}}
& \textbf{HERA} ($k=128$)
& 1.72M
& 0.43 & 0.83 & 1.25 & 0.88 & 0.64 & 0.67 & 0.38 \\

& \textbf{HERA} ($k=256$)
& 5.78M
& 1.36 & 0.55 & 0.43 & 0.83 & 2.14 & 0.64 & 0.87 \\
\midrule

\multirow{2}{*}{\textbf{LLaMA-3-8B}}
& \textbf{HERA} ($k=128$)
& 1.81M
& 0.32 & 0.70 & 0.58 & 0.26 & 0.81 & 0.94 & 0.11 \\

& \textbf{HERA} ($k=256$)
& 6.50M
& 0.78 & 0.75 & 0.37 & 0.22 & 1.30 & 1.20 & 0.09 \\
\midrule

\multirow{2}{*}{\textbf{Qwen2.5-14B}}
& \textbf{HERA} ($k=128$)
& 2.79M
& 0.21 & 0.62 & 0.52 & 0.89 & 2.26 & 0.87 & 0.08 \\

& \textbf{HERA} ($k=256$)
& 9.80M
& 0.43 & 0.21 & 0.32 & 0.71 & 0.37 & 0.22 & 0.04 \\

\bottomrule[1pt]
\end{tabular}
\caption{Standard deviations of the results on \textbf{Mathematical Reasoning} benchmarks over three random seeds. All values are reported in percentage points.}
\label{tab:math_std}
\end{table*}

\begin{table*}[!t]
\centering
\small
\setlength{\tabcolsep}{2mm}
\begin{tabular}{llcccccccccc}
\toprule[1pt]
\textbf{Model} 
& \textbf{Method} 
& \textbf{\#Params} 
& \textbf{BoolQ}
& \textbf{PIQA}
& \textbf{SIQA}
& \textbf{Hella.}
& \textbf{WinoG.}
& \textbf{ARC-c}
& \textbf{ARC-e}
& \textbf{OBQA}
& \textbf{Avg} \\
\midrule

\multirow{2}{*}{\textbf{Gemma-7B}}
& \textbf{HERA} ($k=128$)
& 1.72M
& 1.74 & 0.44 & 1.62 & 0.74 & 0.78 & 1.15 & 0.74 & 0.57 & 0.68 \\

& \textbf{HERA} ($k=256$)
& 5.78M
& 1.62 & 0.40 & 0.70 & 0.21 & 0.41 & 0.04 & 0.21 & 0.66 & 0.39 \\
\midrule

\multirow{2}{*}{\textbf{LLaMA-3-8B}}
& \textbf{HERA} ($k=128$)
& 1.81M
& 0.07 & 0.37 & 0.40 & 0.07 & 0.68 & 0.42 & 0.19 & 0.84 & 0.16 \\

& \textbf{HERA} ($k=256$)
& 6.50M
& 0.37 & 0.17 & 0.27 & 0.23 & 0.58 & 0.18 & 0.28 & 0.50 & 0.22 \\
\midrule

\multirow{2}{*}{\textbf{Qwen2.5-14B}}
& \textbf{HERA} ($k=128$)
& 2.79M
& 0.28 & 0.05 & 0.46 & 0.00 & 0.43 & 0.30 & 0.08 & 0.10 & 0.08 \\

& \textbf{HERA} ($k=256$)
& 9.80M
& 0.37 & 0.25 & 0.25 & 0.05 & 0.12 & 0.45 & 0.10 & 0.38 & 0.05 \\

\bottomrule[1pt]
\end{tabular}
\caption{Standard deviations of the results on \textbf{Commonsense Reasoning} benchmarks over three random seeds. All values are reported in percentage points.}
\label{tab:commonsense_std}
\end{table*}

\subsection{Commonsense Reasoning}
\label{app:commonsense_datasets}

For commonsense reasoning, a 170K-example training set is assembled from eight tasks, covering diverse cognitive dimensions including physical, social, and scientific reasoning \cite{llmadapters}.  Following adaptation, the model is evaluated on the standard validation or test sets of BoolQ, PIQA, SIQA, HellaSwag, WinoGrande, ARC-e, ARC-c, and OBQA. Crucially, the training data and evaluation targets are strictly isolated during the entire training pipeline to prevent any downstream data contamination. The resulting inference metrics are obtained completely via raw token sequence generation without any iterative oracle correction or ensemble voter routing. Table~\ref{tab:commonsense_dataset_statistics} summarizes the detailed statistics of these benchmarks.

\section{Baselines}
We compare our proposed method against the following strong PEFT baselines:
\begin{itemize}[leftmargin=15pt]
    \item \textbf{LoRA} \cite{lora} freezes the pretrained weights and learns low-rank updates.
    \item \textbf{DoRA} \cite{dora} decomposes each weight into magnitude and direction components, applying LoRA to update the direction while separately learning the magnitude.
    \item \textbf{MELoRA} \cite{melora} organizes multiple mini-LoRA modules into a block-diagonal update, enabling a higher update rank under a comparable parameter budget.
    \item \textbf{HydraLoRA} \cite{hydralora} adopts a shared down-projection matrix and multiple up-projection matrices, using a trainable router to combine adaptation heads.
    \item \textbf{TopLoRA} \cite{toplora} learns token-wise input-output projections by dynamically modulating LoRA weights according to each input token.
    \item \textbf{HiRA} \cite{hira} introduces Hadamard high-rank adaptation to overcome the rank limitation of LoRA and improve the expressiveness of updates.
    \item \textbf{RandLoRA} \cite{randlora} constructs updates by learning linear combinations of fixed bases, optimizing only lightweight diagonal scaling coefficients.
    \item \textbf{KronA} \cite{krona} replaces low-rank decomposition with Kronecker product-based adapters, enabling more expressive weight updates.
\end{itemize}

\begin{table}[t]
    \centering
    \small
    \setlength{\tabcolsep}{2mm}
    
    \begin{tabular}{lccc}
        \toprule
        \textbf{Dataset} & \textbf{Usage} & \textbf{\# Samples} & \textbf{Answer Type} \\
        \midrule
        AddSub     & Evaluation & 395  & Numeric \\
        MultiArith & Evaluation & 600  & Numeric \\
        SingleEq   & Evaluation & 508  & Numeric \\
        GSM8K      & Evaluation & 1,319 & Numeric \\
        AQuA       & Evaluation & 254  & Multiple-choice \\
        SVAMP      & Evaluation & 1,000 & Numeric \\
        \bottomrule
    \end{tabular}
    \caption{Statistics of the mathematical reasoning datasets.}
    \label{tab:math_dataset_statistics}
\end{table}

\begin{table}[t]
    \centering
    \small
    \setlength{\tabcolsep}{2mm}

    \begin{tabular}{lrrc}
        \toprule
        \textbf{Dataset} & \textbf{\# Train} & \textbf{\# Evaluation} & \textbf{Answer Type} \\
        \midrule
        BoolQ       & 9.4K  & 3,270  & Yes/No \\
        PIQA        & 16.1K & 1,830  & Multiple-choice \\
        SIQA        & 33.4K & 1,954  & Multiple-choice \\
        HellaSwag   & 39.9K & 10,042 & Multiple-choice \\
        WinoGrande  & 63.2K & 1,267  & Multiple-choice \\
        ARC-e       & 1.1K  & 2,376  & Multiple-choice \\
        ARC-c       & 2.3K  & 1,172  & Multiple-choice \\
        OBQA        & 5.0K  & 500    & Multiple-choice \\
        \bottomrule
    \end{tabular}
    \caption{Statistics of the commonsense reasoning datasets.}
    \label{tab:commonsense_dataset_statistics}
\end{table}

\section{Implementation Details}
\label{app:implementation_details}

All experiments are optimized using the AdamW optimizer~\cite{adamw} with hyperparameters set to $\beta_1=0.9$, $\beta_2=0.999$, $\epsilon=10^{-8}$, and zero weight decay. During the training phase, we employ a batch size of 16, apply a linear learning rate warm-up over the first 100 steps, and constrain the maximum sequence length to $256$ tokens. The training process for all models is consistently executed for a single epoch using the training sets structurally derived from the LLM-Adapters framework \cite{llmadapters}. 

For all methods, adapters are uniformly applied to the query, key, and value projection weights of the attention layers. To ensure a rigorous and fair comparison under matched trainable parameter budgets, we evaluate LoRA baselines with varying rank settings alongside our HERA method configured at $k=128$ or $k=256$. 

The task-specific hyperparameter configurations, including the learning rates (LR) and regularization coefficients $\lambda$ across the different backbone models (Qwen2.5-14B, LLaMA-3-8B, and Gemma-7B) and task domains (Mathematical and Commonsense Reasoning), are detailed in Table~\ref{tab:hyperparameters}. All individual experimental trials are independent and executed on a single NVIDIA A800 (80GB) or an NVIDIA RTX 6000 GPU, depending on the computational demands of the backbone scale.

\begin{table}[t]
\centering
\small
\setlength{\tabcolsep}{2mm}
\begin{tabular}{lcccc}
\toprule
\textbf{Model} 
& \textbf{Task}
& $\boldsymbol{k}$
& \textbf{LR}
& $\boldsymbol{\lambda}$ \\
\midrule

\multirow{4}{*}{\textbf{Qwen2.5-14B}}
& \multirow{2}{*}{Math.}
& 128 & 0.008 & 0.1 \\
&
& 256 & 0.008 & 0.1 \\
\cmidrule(lr){2-5}
& \multirow{2}{*}{Common.}
& 128 & 0.008 & 0.5 \\
&
& 256 & 0.008 & 0.5 \\
\midrule

\multirow{4}{*}{\textbf{LLaMA-3-8B}}
& \multirow{2}{*}{Math.}
& 128 & 0.008 & 0.1 \\
&
& 256 & 0.008 & 0.1 \\
\cmidrule(lr){2-5}
& \multirow{2}{*}{Common.}
& 128 & 0.003 & 0.05 \\
&
& 256 & 0.003 & 0.05 \\
\midrule

\multirow{4}{*}{\textbf{Gemma-7B}}
& \multirow{2}{*}{Math.}
& 128 & 0.005 & 0.1 \\
&
& 256 & 0.008 & 0.1 \\
\cmidrule(lr){2-5}
& \multirow{2}{*}{Common.}
& 128 & 0.003 & 0.01 \\
&
& 256 & 0.003 & 0.01 \\
\bottomrule

\end{tabular}
\caption{Hyperparameter settings for different backbone models and tasks.}
\label{tab:hyperparameters}
\end{table}

\section{Additional Experimental Results}
\label{app:additional_results}

We provide additional results on the robustness of HERA across different random seeds. Specifically, Table~\ref{tab:math_std} and Table~\ref{tab:commonsense_std} report the sample standard deviations calculated over three random seeds on the Mathematical Reasoning and Commonsense Reasoning benchmarks, respectively. Combined with the average performance metrics presented in the main text, these stability results provide a comprehensive and variance-aware evaluation of HERA across various backbone architectures and parameter scales $k$. Furthermore, the low variance across disparate runs highlights the resilience of HERA against parameter initialization noise.


\end{document}